\documentclass[letterpaper]{article}
\usepackage[preprint]{aaai2027}
\usepackage[hyphens]{url}
\usepackage{graphicx}
\usepackage{natbib}
\usepackage{caption}
\usepackage{algorithm}
\usepackage{algorithmic}
\usepackage{colortbl}
\usepackage{xcolor}
\usepackage{amsmath,amssymb}

\makeatletter
\newcommand{\MarkerGlyph}[2]{%
    \font\markerfont=gbsnu#1 at \f@size pt\relax
    \markerfont\char"#2\relax
}
\makeatother

\DeclareRobustCommand{\ChineseAnswerMarker}{%
    \mbox{%
        \MarkerGlyph{52}{06}%
        \MarkerGlyph{7c}{7B}%
        \MarkerGlyph{7e}{D3}%
        \MarkerGlyph{67}{9C}%
        \MarkerGlyph{ff}{1A}%
    }%
}
\usepackage{newfloat}
\usepackage{listings}
\DeclareCaptionStyle{ruled}{labelfont=normalfont,labelsep=colon,strut=off}
\floatstyle{ruled}
\newfloat{listing}{tb}{lst}{}
\floatname{listing}{Listing}

\usepackage{booktabs}

\newcommand{\NAME}{\textbf{MARPO}}

\title{
Beyond Uniform Rewards: Shaping Margins at Decision Boundaries for\\
Group Relative Policy Optimization
}

\author{
    Wenhao Dong\textsuperscript{\rm 1,2}%
    \thanks{This work was done during an internship at MYBank, Ant Group.},
    Jiexiang Wang\textsuperscript{\rm 1},
    Lirong Gao\textsuperscript{\rm 1},\\
    Jinglei Chen\textsuperscript{\rm 1},
    Sheng Guo\textsuperscript{\rm 1}\corresponding,
    Xiao-Ping Zhang\textsuperscript{\rm 2}\corresponding
}

\affiliations{
    \mbox{\textsuperscript{\rm 1}MYBank, Ant Group
    \qquad
    \textsuperscript{\rm 2}SIGS, Tsinghua University}\\[2pt]
    Correspondence:
    \textcolor{emailpurple}{
        \texttt{guosheng.guosheng@mybank.cn},
        \texttt{xiaoping.zhang@sz.tsinghua.edu.cn}}\\[2pt]
    \textcolor{emailpurple}{
        \texttt{dongwh24@mails.tsinghua.edu.cn}}
    \quad
    \textcolor{githubpink}{
        \faGithub\,
        \url{https://github.com/win521424/MARPO}
    }
}

\usepackage{fontawesome5}

\definecolor{githubpink}{HTML}{D85B91}
\definecolor{emailpurple}{HTML}{9380B5}

\begin{document}

\maketitle

\begin{abstract}

Reinforcement Learning with Verifiable Rewards (RLVR) has emerged as an effective paradigm for eliciting reasoning capabilities in large language models (LLMs), yet its application to classification tasks with limited label spaces remains challenging. Existing RLVR methods either rely on binary correctness rewards, which provide insufficient discrimination among trajectories, or leverage likelihood-based rewards that optimize absolute confidence while ignoring the competition among candidate labels.
To address this issue, we propose \NAME{}, a \textbf{M}argin-\textbf{A}ware \textbf{R}elative \textbf{P}olicy \textbf{O}ptimization framework that aligns reward optimization with the inherent decision process of classification tasks by explicitly modeling the relative advantage between the gold label and its top incorrect label.
Specifically, \NAME{} introduces a margin-aware reward based on length-normalized token-level likelihood differences and further employs a margin-aware curriculum learning strategy that dynamically prioritizes challenging samples near the decision boundary for optimization.
Extensive experiments across diverse classification benchmarks demonstrate that \NAME{} consistently outperforms existing RLVR approaches, achieving substantial improvements over standard GRPO and strong baselines, and validating the effectiveness of decision-aligned reward design for improving LLM reasoning on classification tasks.

\end{abstract}

\section{Introduction}

\begin{figure}[t]
\centering
\includegraphics[width=\linewidth]{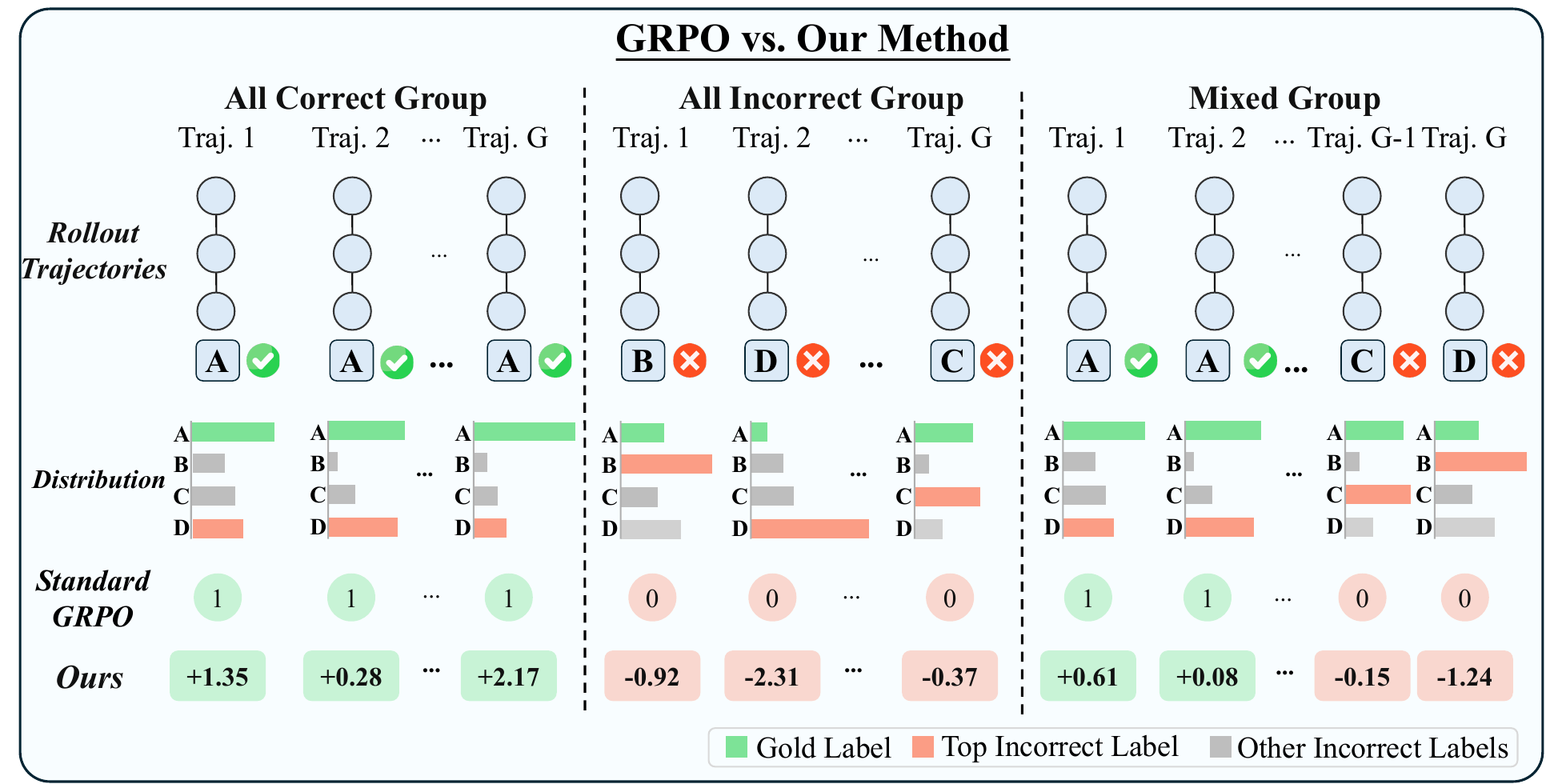}

\caption{
Reward comparison between standard GRPO and our method. Binary rewards
yield zero advantages in all-correct or all-incorrect groups, whereas
our margin-aware rewards can still distinguish trajectories within such groups.
}

\label{fig:reward_resolution}
\end{figure}

The Reinforcement Learning with Verifiable Rewards (RLVR) has been proven effective in eliciting CoT reasoning capabilities in LLMs, achieving remarkable performance on complex reasoning tasks such as mathematics and code generation~\cite{guo2025deepseekr1,du2025kimi,hu2025openreasonerzero}.
As a commonly used RLVR optimization algorithm, the standard Group Relative Policy Optimization (GRPO) algorithm reinforces high-quality reasoning trajectories by assigning binary rewards and estimating group-relative advantages~\cite{shao2024deepseekmath}, which works well for tasks with large and diverse solution spaces. However, for classification tasks with limited label spaces, different reasoning trajectories often produce the same predicted label, frequently resulting in all-correct or all-incorrect groups. As shown in Figure~\ref{fig:reward_resolution}, in such cases, binary rewards fail to distinguish trajectories of varying quality, limiting the model's ability to learn fine-grained reasoning differences and severely hindering efficient policy optimization.

Recent RLVR studies have improved standard GRPO along two lines. The first line introduces \textbf{\textit{consistency-based verifiable signals}}: ACRE~\cite{huang2025acre} designs an option-permutation consistency reward to enforce answer invariance under label reordering, while Self-Consistency Sampling (SCS)~\cite{wang2025scs} derives consistency scores by aggregating perturbed and resampled outputs, providing more stable training signals than binary rewards. The second line exploits \textbf{\textit{model-intrinsic verifier-free signals}}: VeriFree~\cite{zhou2026verifree} optimizes the conditional probability of the gold label, JEPO~\cite{tang2025jepo} optimizes its expected log-likelihood, RLPR~\cite{yu2025rlpr} averages reference token probabilities with debiasing and reward stabilization, NOVER~\cite{liu2025nover} ranks trajectories by reference answer perplexity, and likelihood-based reward~\cite{kwiatkowski2026likelihood} designs directly utilize token-level log-probabilities. Although these methods improve reward density, none of them explicitly models the competition among candidate labels. Specifically, consistency-based objectives only evaluate whether a trajectory robustly supports its final answer, while likelihood-based rewards merely measure the model's absolute support for the gold label.

From the perspective of classification decision-making, policy optimization should focus on the relative advantage of the gold label over competing labels rather than merely maximizing its absolute likelihood. Specifically, since classification predictions are typically determined by the relative probabilities or scores among candidate labels, the key factor is whether the gold label achieves a sufficient decision margin over its top incorrect label. Simply increasing the gold label probability without improving its relative ranking or enlarging the margin may not change the final prediction~\cite{holtzman2021surface,wiegreffe2023probability}. Therefore, reward designs in existing RLVR methods that fail to explicitly model the relative advantage among candidate labels are misaligned with classification decision rules, thereby limiting their effectiveness on classification tasks. Table~\ref{tab:reward_comparison} summarizes the differences among these RLVR methods.

To address this challenge, we propose \textbf{M}argin-\textbf{A}ware \textbf{R}elative \textbf{P}olicy \textbf{O}ptimization (\NAME) framework
for classification tasks with limited label spaces.
Unlike previous RLVR methods, \NAME{} explicitly models the relative advantage among labels through margin-based rewards and dynamically selects samples near the candidate decision boundary for optimization. Specifically, \NAME{} consists of two stages. First, in the \textbf{Margin-Aware Reward Modeling} stage, it scores candidate outputs using length-normalized token-level log-likelihood and defines the trajectory reward as the score difference between the gold label and its top incorrect label. Compared with binary correctness rewards or gold-only likelihood-based rewards, this comparative reward provides denser supervision signals that are better aligned with the classification decision process. Second, in the \textbf{Margin-Aware Curriculum Learning} stage, \NAME{} estimates the model’s learning progress on different samples based on the margin rewards obtained during rollouts and dynamically focuses on challenging samples near the decision boundary for further optimization. Through the joint optimization of reward modeling and curriculum learning, \NAME{} effectively improves decision-making ability on classification tasks.
Extensive experiments demonstrate that \NAME{} outperforms standard GRPO (\textbf{+4.25 percentage points}) and VeriFree, the strongest evaluated RLVR baseline in terms of average accuracy (\textbf{+2.09 percentage points}), across eight classification benchmarks.

In summary, our contributions are as follows:
\begin{itemize}

\item We reveal that existing RLVR rewards are insufficient for classification tasks: binary rewards lack discrimination, while gold-only likelihood rewards ignore candidate competition.

\item We propose \NAME{}, a margin-aware RLVR framework that leverages top incorrect label likelihood margins as comparative rewards and adopts margin-aware curriculum learning for adaptive optimization.

\item Extensive experiments on various classification benchmarks demonstrate the effectiveness of \NAME{}, achieving 87.98\% average accuracy and consistently outperforming existing RLVR methods.

\end{itemize}

\begin{table}[t]
\centering
\small
\renewcommand{\arraystretch}{1.20}

\resizebox{\columnwidth}{!}{
\begin{tabular}{@{}llcc@{}}
\toprule
\textbf{Method}
&
\textbf{Core Reward Signal}
&
\textbf{Comp.}
&
\textbf{Type}
\\
\midrule

VeriFree
&
$p_{\theta}(y^\star\mid x,z)$
&
No
&
Absolute
\\

JEPO
&
$\mathbb{E}_{z}\!\left[\log p_{\theta}(y^\star\mid x,z)\right]$
&
No
&
Absolute
\\

RLPR
&
$\frac{1}{T}\sum_{t=1}^{T}p_t^\star$
&
No
&
Absolute
\\

NOVER
&
$\mathrm{Rank}\!\left[-\mathrm{PPL}(y^\star\mid x,z)\right]$
&
No
&
Absolute
\\

Likelihood
&
$\frac{1}{T}\sum_{t=1}^{T}\log p_t^\star$
&
No
&
Absolute
\\

\NAME{}
&
$\boldsymbol{s_y-\max_{c\neq y}s_c}$
&
\textbf{Yes}
&
\textbf{Comparative}
\\

\bottomrule
\end{tabular}
}

\caption{
Comparison of reward design on different RLVR methods. ``Comp.'' indicates whether the reward
explicitly compares the gold candidate with competing candidates.
}
\label{tab:reward_comparison}
\end{table}

\section{Related Work}

\paragraph{Reinforcement Learning with Verifiable Rewards.}
Early RLVR work used unit-test feedback for code generation
\cite{le2022coderl}, while DeepSeekMath introduced Group Relative Policy
Optimization (GRPO), which estimates relative advantages from grouped
responses without a learned critic \cite{shao2024deepseekmath}. Building on
automatically checkable signals such as exact-answer matching, symbolic
equivalence, and executable tests, subsequent systems, including DeepSeek-R1,
Kimi~k1.5, Open-Reasoner-Zero, SimpleRL-Zoo, and DAPO, scaled rule-based
reinforcement learning to mathematical and general reasoning
\cite{guo2025deepseekr1,du2025kimi,hu2025openreasonerzero,
zeng2025simplerlzoo,yu2025dapo}. RLVR has also been extended to
retrieval-augmented question answering, multi-step search, and synthetic
logical reasoning
\cite{jin2025searchr1,chen2025research,chen2025enigmata,
wong2025logicpuzzlerl}. Meanwhile, recent studies analyze GRPO's effective
objective, policy-gradient structure, and within-group advantage collapse
\cite{mroueh2025grpodynamics,zhou2026demystifyinggrpo,
he2026advantagecollapse}. Despite this progress, most RLVR pipelines still
rely on coarse outcome-level rewards that distinguish success from failure but
provide little information among trajectories sharing the same outcome. This
limitation is especially pronounced in finite-candidate tasks, where distinct
reasoning trajectories often map to the same label and receive homogeneous
group rewards.

\paragraph{Reinforcement Learning with Verifier-Free Rewards.}
Verifier-free reinforcement learning extends RL-style training beyond tasks
with explicit verifiers. VeriFree uses the conditional probability of the
reference answer, whereas JEPO jointly optimizes policy learning and
reference-answer likelihood through a latent-variable formulation
\cite{zhou2026verifree,tang2025jepo}. RLPR combines average reference-token
probabilities with debiasing and reward-variance-based filtering
\cite{yu2025rlpr}; NOVER derives rewards from reference-answer perplexity,
while related work studies probability- and log-probability-based
transformations of likelihood signals
\cite{liu2025nover,kwiatkowski2026likelihood}. Despite differing
parameterizations and stabilization strategies, these methods score the
reference continuation largely in isolation. This is limiting in
finite-candidate tasks such as classification, where prediction requires
selecting one label from a predefined set: increasing the gold-label
likelihood alone does not guarantee that it outranks plausible alternatives or
improves the decision margin. Reinforcement learning has also been applied to
text classification through staged training, task-specific rewards, and
curriculum strategies
\cite{zeng2025gta,zhao2025trustworthiness,feng2025intent}. However,
trajectory-level rewards that explicitly model likelihood competition among
task-defined candidates remain underexplored. \NAME{} instead computes the
log-likelihood margin between the gold label and the highest-scoring incorrect
candidate, directly supervising the decision boundary.

\section{Preliminaries}
\label{sec:preliminaries}

\paragraph{Problem Setup.}

We study reinforcement learning with verifiable rewards (RLVR) for classification. Let $(x,y)\sim\mathcal{D}$ denote a classification instance, where $x$ is the input and $y$ is the gold label. Each instance is associated with a predefined label set
\begin{equation}
\mathcal{Y}(x)=\{c_1,\ldots,c_{K_x}\},
\qquad y\in\mathcal{Y}(x),
\label{eq:label_set}
\end{equation}
Where $K_x$ denotes the number of possible labels. The input and its label set are converted into a prompt $p=p(x,\mathcal{Y}(x))$.

For each prompt, the behavior policy samples a group of $G$ responses:
\begin{equation}
o_i=(z_i,a_i)
\sim
\pi_{\theta_{\mathrm{old}}}(\cdot\mid p),
\qquad i=1,\ldots,G,
\label{eq:classification_rollout}
\end{equation}
where $z_i$ denotes the reasoning trajectory and $a_i$ denotes the final
answer. A task-specific parser extracts the predicted label from the final
answer:
\begin{equation}
\hat{y}_i=\operatorname{Parse}(a_i).
\label{eq:parsed_prediction}
\end{equation}

We adopt GRPO to optimize the policy. GRPO estimates the
advantage of each response by normalizing its reward relative to other
responses sampled for the same prompt:
\begin{equation}
A_i
=
\frac{r_i-\bar{r}}{s_r+\varepsilon},
\qquad
\bar{r}
=
\frac{1}{G}\sum_{j=1}^{G}r_j,
\label{eq:grpo_advantage}
\end{equation}
where $s_r$ is the within-group reward standard deviation, $r_i$ denotes the scalar reward and $\varepsilon$
is a small constant for numerical stability. This group-relative estimation
removes the need for a separately learned value model.

For the $t$-th token of response $o_i$, the importance ratio between the
current policy and the behavior policy is
\begin{equation}
\rho_{i,t}(\theta)
=
\frac{
\pi_{\theta}(o_{i,t}\mid p,o_{i,<t})
}{
\pi_{\theta_{\mathrm{old}}}(o_{i,t}\mid p,o_{i,<t})
}.
\label{eq:grpo_ratio}
\end{equation}
The policy is optimized using the clipped surrogate objective
\begin{equation}
\begin{aligned}
\mathcal{J}_{\mathrm{clip}}(\theta)
&= \mathbb{E}_{i,t}[
\min(\rho_{i,t}(\theta)A_i,\\
&\quad \operatorname{clip}(
\rho_{i,t}(\theta), 1-\epsilon, 1+\epsilon
)A_i)],
\end{aligned}
\label{eq:grpo_clipped_objective}
\end{equation}
together with KL regularization toward a reference policy:
\begin{equation}
\mathcal{J}_{\mathrm{GRPO}}(\theta)
=
\mathcal{J}_{\mathrm{clip}}(\theta)
-
\beta
D_{\mathrm{KL}}
\left(
\pi_{\theta}\Vert\pi_{\mathrm{ref}}
\right),
\label{eq:grpo_objective}
\end{equation}
where $\epsilon$ is the clipping coefficient and $\beta$ controls the
strength of KL regularization.

\section{Methodology}
In this section, we introduce  \textbf{M}argin-\textbf{A}ware \textbf{R}elative \textbf{P}olicy \textbf{O}ptimization (\NAME) framework for classification tasks.

\subsection{Overview}
\label{sec:method_overview}

\begin{figure*}[t]
\centering
\includegraphics[width=\linewidth]{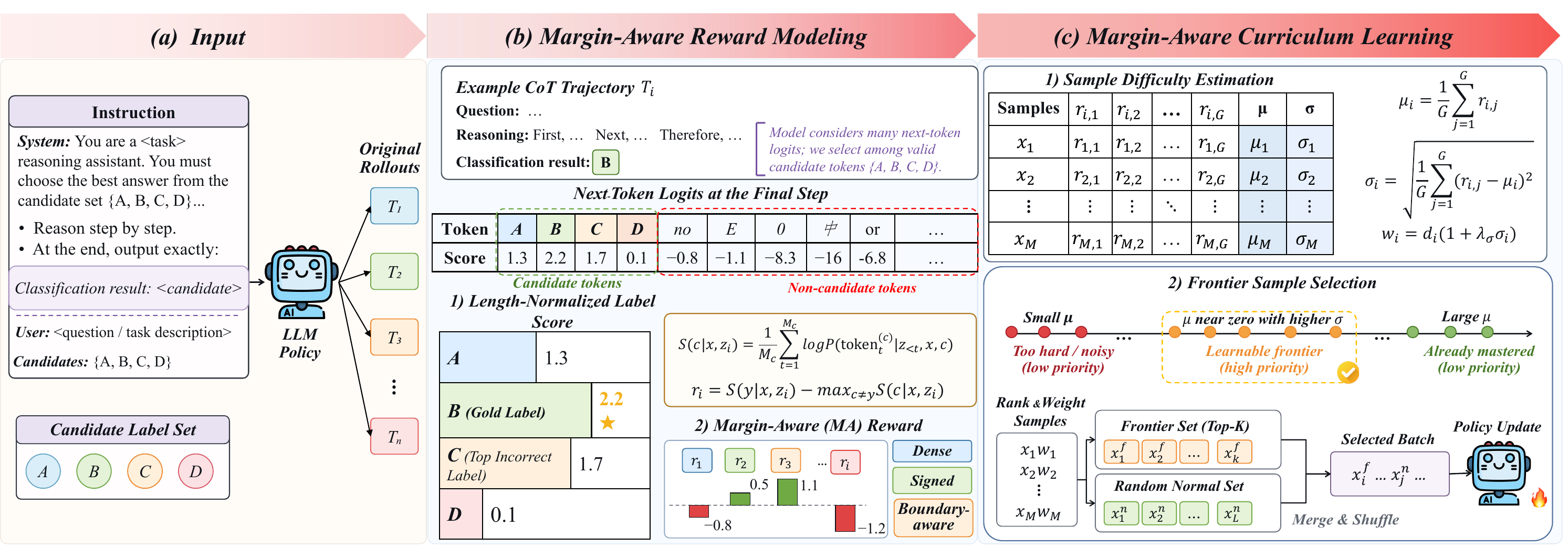}
\caption{
Overview of \NAME{}. Given an input and its candidate set, Margin-Aware Reward Modeling assigns each rollout a signed gold-versus-top-incorrect-label
margin, while Margin-Aware Curriculum Learning uses aggregated rollout
statistics to prioritize near-boundary samples for subsequent policy updates.
}
\label{fig:method}
\end{figure*}

Unlike existing RLVR methods that optimize classification through binary correctness signals, \NAME{} explicitly models the relative advantage of the gold label over incorrect labels, providing supervision that is directly aligned with classification decision rules.
As illustrated in Figure~\ref{fig:method}, \NAME{} consists of two main stages: (i) \textbf{Margin-Aware Reward Modeling}, which explicitly models the relative advantage of the gold label over its top incorrect label to provide dense, decision-aligned supervision signals; and (ii) \textbf{Margin-Aware Curriculum Learning}, which dynamically prioritizes challenging samples near the decision boundary based on their rollout margins, enabling more focused and adaptive optimization.

\subsection{Margin-Aware Reward Modeling}
\label{sec:boundary_aware_reward_learning}
In this stage, we bridge token-level probabilities and label-level evaluation with length-normalized label scores, define the MA reward as the margin between the gold label and top incorrect label, and use it for relative advantage estimation to enable fine-grained, dense policy optimization.

\paragraph{Length-Normalized Label Score} For each candidate label $c \in \mathcal{Y}$, its corresponding verbalizer
is denoted as $v_c = (v_{c,1}, \ldots, v_{c,T_c})$. Since LLMs
perform predictions at the token level, and a classification label may consist
of multiple tokens, token-level probabilities cannot be directly used as
label-level evaluation signals. Therefore, we aggregate the probabilities of
all tokens belonging to the same label to obtain a label-level score.
Specifically, given input $x$ and reasoning prefix $z_i$, we compute the length-normalized label score as:
\begin{equation}
s_c(x, z_i) = \frac{1}{T_c} \sum_{t=1}^{T_c} \log \pi_{\theta_{\mathrm{old}}}
\left( v_{c,t} \mid x, z_i, v_{c,<t} \right).
\label{eq:candidate_score}
\end{equation}
This score aggregates the token-level log-likelihoods of all tokens in the
verbalizer corresponding to candidate label $c$ into a unified label-level
representation, serving as a measure of the model's generation tendency toward
that label given input $x$ and reasoning prefix $z_i$.

\paragraph{Margin-Aware (MA) Reward} The length-normalized label score measures the generation likelihood of each
candidate label given a reasoning trajectory. However, optimizing solely the
absolute likelihood of the gold label does not directly encourage the model to
distinguish the correct label from competing ones. To this end, we define the MA reward as the score difference between the gold label and
its top incorrect label:
\begin{equation}
r_i^{\mathrm{MA}}
=
s_y(x,z_i)
-
\max_{c\in\mathcal{Y}\setminus\{y\}}
s_c(x,z_i).
\label{eq:MAR_reward}
\end{equation}
where the max operation selects the most competitive incorrect label under the
current reasoning trajectory. This design concentrates the supervision signal
on the strongest incorrect label, ensuring that the optimization objective
directly corresponds to improving the discriminative advantage of the gold label.
Compared to alternative strategies such as averaging over all negative labels,
the effectiveness of this design is empirically validated in Table~\ref{tab:reward_designs}.

\paragraph{Interpretation of $r_i^{\mathrm{MA}}$ from a Probability Perspective} Furthermore, let $\bar{p}_c(x,z_i) = \exp(s_c(x,z_i))$ denote the geometric
mean of the token-level probabilities in the verbalizer of candidate label $c$.
The above reward then admits the following equivalent form:
\begin{equation}
r_i^{\mathrm{MA}} = \log \frac{\bar{p}_y(x, z_i)}{\max_{c \neq y} \bar{p}_c(x, z_i)}
\end{equation}
This reveals that \NAME{} optimizes the relative likelihood advantage of the
gold label over its top incorrect label, rather than simply maximizing the
absolute likelihood of the gold label, thereby ensuring that the reward signal  directly reflects the contribution of the current reasoning trajectory to the classification decision boundary.

\paragraph{Relative Advantage Estimation}
\label{sec:group_optimization}
Based on the MA reward, we adopt the REINFORCE Leave-One-Out (RLOO)
estimator~\cite{ahmadian2024back} to compute the relative advantage of each
trajectory:
\begin{equation}
\mathcal{A}_i^{\mathrm{MA}}
=
r_i^{\mathrm{MA}}
-
\frac{1}{G-1}
\sum_{j\neq i} r_j^{\mathrm{MA}}.
\label{eq:MAR_advantage}
\end{equation}
This estimator uses the average reward of the remaining trajectories within the same group as a baseline, measuring the marginal contribution of the current trajectory relative to other trajectories in the group, thereby enabling fine-grained intra-group credit assignment.

Notably, the MA reward uses a continuous decision-boundary margin to measure the separability between the gold label and top incorrect label. Thus, even when all trajectories produce the same final prediction, MA can still distinguish them by their margins, providing denser and more informative signals for policy optimization.

\subsection{Margin-Aware Curriculum Learning}
\label{sec:bfc}
The MA reward captures the decision margin of an individual rollout, but a single trajectory cannot reliably reflect the model’s learning state on a sample. As policy optimization progresses, training should focus on samples near the decision boundary while reducing emphasis on well-learned samples. Therefore, the Margin-Aware Curriculum Learning (MACL) stage aggregates MA rewards across multiple rollouts to estimate sample-level learning states and guide adaptive curriculum scheduling.

\paragraph{Sample Difficulty Estimation} To stably estimate sample-level learning state, we model sample difficulty by leveraging the statistics (mean $\mu_n^{(u)}$ and standard deviation $\sigma_n^{(u)}$) of MA rewards across multiple rollouts of the same sample:
\begin{equation}
\begin{aligned}
\mu_n^{(u)}
&=
\frac{1}{G}
\sum_{i=1}^{G}
r_{n,i}^{\mathrm{MA}},
\\
\sigma_n^{(u)}
&=
\sqrt{
\frac{1}{G}
\sum_{i=1}^{G}
\left(
r_{n,i}^{\mathrm{MA}}
-
\mu_n^{(u)}
\right)^2
},
\end{aligned}
\label{eq:bfc_statistics}
\end{equation}
where $\mu_n^{(u)}$ captures the model's overall decision boundary for a given sample and $\sigma_n^{(u)}$ measures prediction consistency across different reasoning trajectories.
Building on these two statistics, we further design \textit{Margin-Aware Boundary Score} to jointly represent the overall decision boundary and prediction consistency.

\begin{table*}[t]
\centering
\footnotesize
\setlength{\tabcolsep}{2.4pt}
\renewcommand{\arraystretch}{1.12}
\resizebox{0.95\linewidth}{!}{%
\begin{tabular*}{\textwidth}{
@{\extracolsep{\fill}}
p{0.225\textwidth}
ccccccccc
@{}
}
\toprule

\multicolumn{1}{c}{}
&
\multicolumn{4}{c}{\textbf{Text Classification}}
&
\multicolumn{2}{c}{\textbf{Mathematical MCQA}}
&
\multicolumn{2}{c}{\textbf{Domain-Specific MCQA}}
&
\\[-2pt]

\cmidrule(lr){2-5}
\cmidrule(lr){6-7}
\cmidrule(lr){8-9}
\textbf{Model / Method}
&
\shortstack{\textbf{MASSIVE}\\\textbf{-en}}
&
\shortstack{\textbf{MASSIVE}\\\textbf{-ch}}
&
\textbf{THUC}
&
\shortstack{\textbf{Contract}\\\textbf{NLI}}
&
\textbf{AQuA}
&
\textbf{MathQA}
&
\textbf{CMExam}
&
\textbf{CaseHOLD}
&
\textbf{Avg.}
\\

\midrule

\multicolumn{10}{@{}c}{\cellcolor[HTML]{EFEFEF}
\textit{\textbf{Instruction-Tuned Base Models}}
}
\\
\midrule

Qwen3-4B-Instruct
& 70.44
& 70.61
& 67.61
& 66.85
& 74.80
& 77.45
& 72.07
& 49.74
& 68.70
\\

Qwen3-8B
& 77.30
& 74.48
& 75.10
& 72.52
& 75.20
& 76.42
& 76.85
& 55.47
& 72.92
\\

Llama-3.1-8B-Instruct
& 67.32
& 54.90
& 69.60
& 47.13
& 57.48
& 69.08
& 54.64
& 64.19
& 60.54
\\

DeepSeek-R1-Distill-Qwen-7B
& 63.98
& 61.97
& 65.62
& 51.89
& 79.13
& 81.23
& 34.78
& 52.60
& 61.40
\\

Qwen3-14B
& 73.84
& 69.67
& 77.35
& 77.73
& 79.92
& 80.54
& 80.70
& 71.37
& 76.39
\\

Qwen3-1.7B
& 69.23
& 42.57
& 40.07
& 61.80
& 74.40
& 76.11
& 57.21
& 59.46
& 60.11
\\

\midrule

\multicolumn{10}{@{}c}{\cellcolor[HTML]{EFEFEF}
\textit{\textbf{Post-Training on Qwen3-4B-Instruct}}
}
\\
\midrule
GRPO
& 89.40
& 88.60
& 91.50
& 82.90
& 83.07
& 84.59
& 75.92
& 73.86
& 83.73
\\

RLOO
& 90.11
& 89.21
& 92.30
& 80.97
& 84.25
& 80.90
& 75.08
& 74.99
& 83.48
\\

VeriFree
& 89.98
& 89.64
& 91.27
& 80.98
& 86.87
& 89.76
& 79.50
& 79.10
& 85.89
\\

RLPR
& 89.27
& 86.89
& 86.33
& 76.52
& 88.58
& 86.70
& 77.83
& 73.57
& 83.21
\\

\NAME{} w/o MACL
& 91.50
& 90.70
& 94.86
& 85.10
& 88.58
& 89.70
& 78.56
& 79.71
& 87.34
\\

\textbf{\NAME{}}
& \textbf{91.76}
& \textbf{90.98}
& \textbf{95.13}
& \textbf{85.87}
& \textbf{89.34}
& \textbf{90.31}
& \textbf{79.81}
& \textbf{80.60}
& \textbf{87.98}
\\

\bottomrule
\end{tabular*}
}
\caption{
Main results on eight finite-answer-space benchmarks. All values are test
accuracy (\%). Post-training methods use Qwen3-4B-Instruct as the common
backbone. Bold values indicate the best result within each block. \NAME{} w/o MACL
uses the MA reward alone, while \NAME{} additionally
applies the Margin-Aware Curriculum Learning (MACL).
}
\label{tab:main_results}
\end{table*}

$\bullet$ \emph{Margin-Aware Boundary Score.}
Since the MA rewards may vary substantially across different curriculum rounds, directly estimating sample difficulty using the raw \(\mu_n^{(u)}\) and \(\sigma_n^{(u)}\) can be unstable during training. Therefore, we adopt the following strategy: (1) normalize the absolute mean margin $\lvert\mu_n^{(u)}\rvert$ using the median absolute mean margin across samples:
\begin{equation}
\begin{gathered}
a_{\mu}^{(u)}
=
\text{median}_{m\in\mathcal{S}_u}
\left|\mu_m^{(u)}\right|,
\\[3pt]
d_n^{(u)}
=
\exp\left(
-\frac{\left|\mu_n^{(u)}\right|}
{\tau_{\mu}a_{\mu}^{(u)}+\varepsilon}
\right),
\end{gathered}
\label{eq:bfc_proximity}
\end{equation}
 where $\mathcal{S}_u$ is the set of samples with cached rollout statistics at
round $u$, $a_{\mu}^{(u)}$ is their median margin magnitude, $\tau_{\mu}$ controls
the boundary bandwidth, and $\varepsilon$ ensures numerical stability;
(2) transform the rollout dispersion $\sigma_n^{(u)}$ into a bounded score using the median rollout dispersion across samples:
\begin{equation}
\begin{aligned}
a_{\sigma}^{(u)}
&=
\text{median}_{m\in\mathcal{S}_u}
\sigma_m^{(u)},
\\
g_n^{(u)}
&=
\frac{\sigma_n^{(u)}}
{\sigma_n^{(u)}
+\tau_{\sigma}a_{\sigma}^{(u)}
+\varepsilon},
\end{aligned}
\label{eq:bfc_dispersion}
\end{equation}
where $a_{\sigma}^{(u)}$ is the median rollout dispersion and $\tau_{\sigma}$
controls its saturation rate.
The \textit{Margin-Aware Boundary Score} $w_n^{(u)}$ is then computed as:
\begin{equation}
w_n^{(u)}
=
d_n^{(u)}
\left(
1+\lambda_{\sigma}g_n^{(u)}
\right),
\label{eq:bfc_weight}
\end{equation}
where $\lambda_{\sigma}$ controls the contribution of rollout dispersion.

\paragraph{Frontier Sample Selection.}
To preserve the label distribution, examples are ranked by curriculum score
within each gold class, and the top-ranked samples are selected for further
training. Unfilled class quotas are completed by random sampling from the same
class.  Sampling priorities are refreshed every 100 training steps based on cached rollout statistics. At each training step, examples are also uniformly sampled from the full training set, allowing previously unselected examples to re-enter training and update their margin statistics through fresh rollouts. Notably, $\sigma_n^{(u)}$ affects only sample selection and is
not used to normalize the MAR reward or group-relative advantage.

\subsection{MARPO Training}
\label{sec:marpo_training}

MARPO alternates between policy optimization and curriculum scheduling. At
each training step, a batch $\mathcal{B}$ is sampled from the full training
set and incorporates frontier examples selected by MACL when enabled.
The behavior policy generates $G$ trajectories for each example following
Equation~\ref{eq:classification_rollout}. Their MA
rewards and relative advantages are computed using
Equations~\ref{eq:MAR_reward} and~\ref{eq:MAR_advantage}, respectively. The
policy is then updated by
\begin{equation}
\theta^{(u+1)}
\leftarrow
\arg\max_{\theta}
\left[
\mathcal{J}_{\mathrm{clip}}
\bigl(\theta;\mathcal{A}^{\mathrm{MA}}\bigr)
-
\beta D_{\mathrm{KL}}
\left(
\pi_{\theta}\Vert\pi_{\mathrm{ref}}
\right)
\right].
\label{eq:marpo_policy_update}
\end{equation}
The cached rollout statistics are used to update the
curriculum scores according to Equation~\ref{eq:bfc_weight}.
The ranked portion of the frontier subset is constructed
by class-wise selection:
\begin{equation}
\mathcal{F}_{\mathrm{rank}}^{(u+1)}
=
\bigcup_{c\in\mathcal{Y}}
\operatorname{TopK}
\left(
\mathcal{E}_c^{(u)},
K_c^{(u+1)};
w^{(u)}
\right),
\label{eq:marpo_curriculum_update}
\end{equation}
where $\mathcal{E}_c^{(u)}$ contains eligible examples with
cached statistics and gold label $c$.
Unfilled class quotas are completed by random sampling
from the same class.

\section{Experiments}

\subsection{Experimental Setup}
\label{sec:experimental_setup}

\paragraph{Models.}
We conduct post-training experiments on Qwen3-4B-Instruct
\cite{yang2025qwen3} and Llama-3.1-8B-Instruct
\cite{grattafiori2024llama3}. Qwen3-4B-Instruct is the primary backbone,
while Llama-3.1-8B-Instruct evaluates cross-family generalization. We also
evaluate Qwen3-1.7B, Qwen3-8B, Qwen3-14B \cite{yang2025qwen3}, and
DeepSeek-R1-Distill-Qwen-7B \cite{guo2025deepseekr1} without task-specific
post-training as base-model references.

\paragraph{Datasets.}
We conduct experiments on four text classification datasets and four
multiple-choice question answering (MCQA) datasets. The text classification
datasets include THUCNews \cite{guo2016thuctc}, \textsc{MASSIVE-en},
\textsc{MASSIVE-ch} \cite{fitzgerald2022massive}, and ContractNLI
\cite{koreeda2021contractnli}. The MCQA datasets include AQuA
\cite{ling2017program}, MathQA \cite{amini2019mathqa}, CMExam
\cite{liu2023cmexam}, and CaseHOLD \cite{zheng2021casehold}. All datasets use
disjoint training, validation, and test splits.

\paragraph{Baselines.}
We compare with the \textbf{Base Model}, \textbf{GRPO}
\cite{shao2024deepseekmath}, \textbf{RLOO} \cite{ahmadian2024back},
\textbf{VeriFree} \cite{zhou2026verifree}, and \textbf{RLPR}
\cite{yu2025rlpr}. We further evaluate \textbf{\NAME{} w/o MACL}, using only
the proposed margin-aware reward, and \textbf{\NAME{} w/ MACL}, additionally
incorporating Margin-Aware Curriculum Learning.

\subsection{Main Results}
\label{sec:main_results}

The main experimental results are reported in Table~\ref{tab:main_results},
from which we observe that:
(1) \NAME{} effectively improves performance on general text understanding
tasks, achieving an average accuracy of $87.98\%$ across four text
classification and four multiple-choice question answering benchmarks with
Qwen3-4B-Instruct as the backbone.
(2) \NAME{} consistently surpasses existing reinforcement-learning baselines,
outperforming GRPO and VeriFree by $4.25$ and $2.09$ average points,
respectively.
(3) MACL further strengthens the boundary-aware optimization process. Although
\NAME{} without MACL already achieves an average accuracy of $87.34\%$,
introducing the Margin-Aware Curriculum Learning (MACL) further improves it by $0.64$
points to $87.98\%$.
These results demonstrate that both the MA reward and MACL contribute to the strong overall performance of \NAME{}.

\begin{table}[t]
\centering
\footnotesize
\setlength{\tabcolsep}{6pt}
\renewcommand{\arraystretch}{1.12}
\resizebox{0.88\linewidth}{!}{%
\begin{tabular}{@{}lccc@{}}
\toprule
\textbf{Method}
&
\textbf{MASSIVE-ch}
&
\textbf{CaseHOLD}
\\
\midrule

RLOO
& 85.33
& 81.15
\\

VeriFree
& 82.88
& 80.81
\\

\NAME{} w/o MACL
& 89.34
& 83.40
\\

\textbf{\NAME{}}
& \textbf{89.52}
& \textbf{83.76}
\\

\bottomrule
\end{tabular}
}
\caption{
Cross-model results with Llama-3.1-8B-Instruct. All values are test accuracy
(\%). Bold values indicate the best evaluated result on each dataset.
}
\label{tab:llama_results}
\end{table}

The results on Llama-3.1-8B-Instruct are reported in
Table~\ref{tab:llama_results}, from which we observe that \NAME{}
consistently improves performance over RLOO. Specifically, \NAME{}
outperforms RLOO by $4.19$ and $2.61$ percentage points on MASSIVE-ch
and CaseHOLD, respectively. Furthermore, incorporating MACL provides
additional improvements of $0.18$ and $0.36$ percentage points,
respectively. These results demonstrate that the proposed reward and
curriculum remain effective beyond the Qwen model family.

\subsection{Analysis}
\label{sec:experimental_results_analysis}

\paragraph{Impact of Reward Designs}
\label{sec:reward_designs}
\begin{table}[!h]
\centering
\small
\setlength{\tabcolsep}{8pt}
\renewcommand{\arraystretch}{1.10}
\resizebox{1.0\linewidth}{!}{%
\begin{tabular}{lcc}
\toprule
\textbf{Reward Design} & \textbf{Acc.} & \boldmath$\Delta$ \\
\midrule

Binary reward \cite{shao2024deepseekmath}
& 91.50 & -- \\
\midrule

\multicolumn{3}{@{}l}{\textit{Reference-likelihood rewards}} \\

VeriFree (reward only) \cite{zhou2026verifree}
& 89.07 & $-2.43$ \\

NOVER \cite{liu2025nover}
& 80.76 & $-10.74$ \\

Likelihood \cite{kwiatkowski2026likelihood}
& 85.29 & $-6.21$ \\
\midrule

\multicolumn{3}{@{}l}{\textit{Candidate-aware margin rewards}} \\

Mean-incorrect margin
& 94.10 & $+2.60$ \\

Top-3-incorrect margin
& 92.67 & $+1.17$ \\

\textbf{Top-incorrect margin}
& \textbf{94.86} & \textbf{$+3.36$} \\

\bottomrule
\end{tabular}}

\caption{Comparison of different reward designs on THUCNews.
$\Delta$ denotes the accuracy gain in percentage points over the binary
reward. VeriFree here uses only its reward formulation, without the
additional reward-weighted supervision used in Table~\ref{tab:main_results}.}

\label{tab:reward_designs}
\end{table}

To investigate the impact of different reward mechanisms on classification performance, we conduct comparative experiments between the original GRPO binary reward and two types of reward mechanisms: (1) reference-likelihood rewards used in existing methods; and (2) different margin rewards based on \NAME{} framework. As shown in Table~\ref{tab:reward_designs}, reference-likelihood rewards underperform the binary outcome reward. These objectives measure support for the gold answer without explicitly contrasting it against competing candidates. In contrast, all candidate-aware margin variants outperform the binary reward, suggesting that explicitly modeling candidate competition provides a more effective training signal. Among the margin variants, the top-incorrect margin achieves the highest accuracy of $94.86\%$, improving over the binary reward by $3.36$ percentage points. \NAME{} provides a more effective reward design by capturing candidate competition and yielding stronger classification performance.

\paragraph{Impact of Advantage Estimation.}
To isolate the contribution of the MA reward from advantage estimation,
we compare binary and margin rewards under standard GRPO and RLOO
with MACL disabled. As shown in Table~\ref{tab:reward_controls},
the MA reward consistently outperforms the binary reward under both
advantage settings across all three evaluated datasets, demonstrating
the effectiveness of margin-aware reward modeling under different
optimization configurations. Further comparisons with candidate-normalized
rewards are provided in Appendix~\ref{sec:appendix_candidate_rewards}.

\begin{table}[t]
\centering
\footnotesize
\setlength{\tabcolsep}{3pt}
\renewcommand{\arraystretch}{1.12}
\resizebox{\columnwidth}{!}{%
\begin{tabular}{@{}llcccc@{}}
\toprule
\textbf{Reward} &
\textbf{Adv.} &
\textbf{Std} &
\shortstack{\textbf{MASSIVE}\\\textbf{-en}} &
\textbf{MathQA} &
\textbf{CaseHOLD} \\
\midrule
Binary & GRPO & On  & 89.40 & 84.59 & 73.86 \\
Margin & GRPO & On  & \textbf{90.92} & \textbf{85.93} & \textbf{74.80} \\
\midrule
Binary & RLOO & Off & 90.11 & 80.90 & 74.99 \\
Margin & RLOO & Off & \textbf{91.50} & \textbf{89.70} & \textbf{79.71} \\
\bottomrule
\end{tabular}}
\caption{Comparison of binary and margin rewards under different
advantage estimation settings on Qwen3-4B-Instruct with MACL disabled.
Std denotes within-group standard-deviation normalization.
Bold values indicate the better reward within each advantage setting.}
\label{tab:reward_controls}
\end{table}

\paragraph{Impact of Reward Scaling Methods}
\label{sec:ablation}

\begin{table}[t]
\centering
\tiny
\setlength{\tabcolsep}{10pt}
\renewcommand{\arraystretch}{1.}
\resizebox{1.0\linewidth}{!}{%
\begin{tabular}{lcc}
\toprule
\textbf{Setting} & \textbf{Acc.} & \boldmath$\Delta$ \\
\midrule
Binary GRPO & 91.50 & -- \\
\midrule

\multicolumn{3}{@{}l}{\textit{Reward transformation}} \\
\NAME{}, raw margin & \textbf{94.86} & \textbf{+3.36} \\
\NAME{}, sigmoid & 86.79 & -4.71 \\
\NAME{}, tanh & 84.26 & -7.24 \\
\midrule

\multicolumn{3}{@{}l}{\textit{RLOO advantage normalization}} \\
Without std normalization & \textbf{94.86} & \textbf{+3.36} \\
With std normalization & 91.90 & +0.40 \\
\midrule

\multicolumn{3}{@{}l}{\textit{Margin-reward clipping}} \\
Without clipping & \textbf{94.86} & \textbf{+3.36} \\
Clipping at $\pm 20$ & 92.60 & +1.10 \\
\bottomrule
\end{tabular}}
\caption{
Comparison of different reward scaling methods.
}
\label{tab:ablation}
\end{table}
We further analyze the effect of different reward scaling methods. As shown in Table~\ref{tab:ablation}, raw margin-aware rewards achieve the best accuracy of $94.86\%$. Sigmoid and tanh transformations degrade performance, suggesting
that compressing within-group reward differences may weaken
the effectiveness of margin-aware rewards. Standard deviation normalization reduces accuracy to $91.90\%$, while clipping rewards at $\pm20$ lowers it to $92.60\%$, suggesting that preserving the raw reward scale and margin variation is beneficial. Therefore, we use raw margin rewards without normalization or clipping as the default configuration.

\paragraph{Effectiveness of Margin-Aware Curriculum Learning.}
\label{sec:macl_analysis}

As shown in Table~\ref{tab:curriculum_comparison}, MACL consistently
outperforms self-paced learning (SPL)~\cite{kumar2010selfpaced}
and training without curriculum learning across all three evaluated
datasets, supporting the effectiveness of boundary-aware sample selection.

\begin{table}[t]
\centering
\small
\setlength{\tabcolsep}{4pt}
\renewcommand{\arraystretch}{1.12}
\resizebox{\columnwidth}{!}{%
\begin{tabular}{@{}lccc@{}}
\toprule
\textbf{Curriculum} &
\shortstack{\textbf{MASSIVE}\\\textbf{-en}} &
\textbf{MathQA} &
\textbf{CMExam} \\
\midrule
SPL & 89.20 & 87.40 & 77.80 \\
Without MACL & 91.50 & 89.70 & 78.56 \\
MACL & \textbf{91.76} & \textbf{90.31} & \textbf{79.81} \\
\bottomrule
\end{tabular}}
\caption{Comparison of different curriculum learning strategies.
All values are test accuracy (\%).}
\label{tab:curriculum_comparison}
\end{table}

\paragraph{Boundary Alignment During Training.}
\label{sec:boundary_alignment}

\begin{figure}[t]
    \centering
    \includegraphics[width=\linewidth]{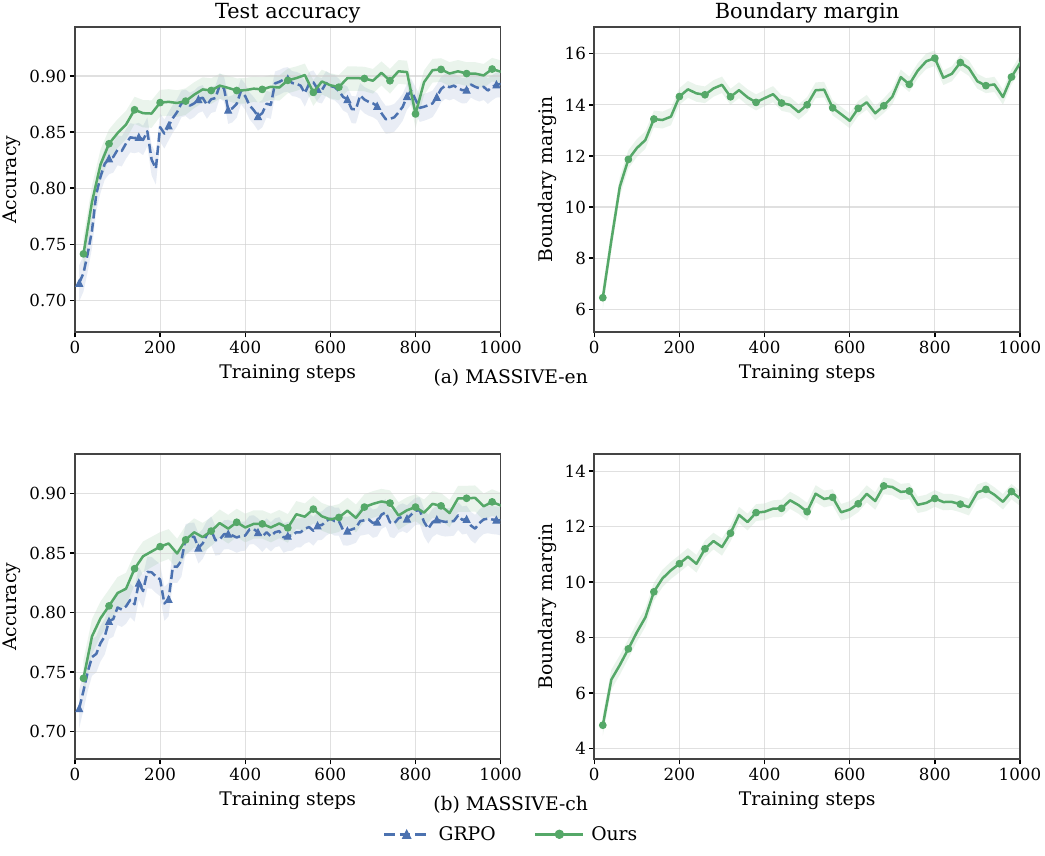}
    \caption{
    Validation accuracy and held-out boundary-margin dynamics. \NAME{}
    consistently outperforms GRPO, while its boundary margin increases and
    stabilizes during training.
    }
    \label{fig:boundary_alignment}
\end{figure}

To examine whether \NAME{} improves finite-candidate prediction by enlarging
the margin between the gold label and its top incorrect label, we track
validation accuracy and mean Margin-Aware Reward during training.
Figure~\ref{fig:boundary_alignment} reports these dynamics on
\textsc{MASSIVE-en} and \textsc{MASSIVE-ch}. \NAME{} achieves higher
validation accuracy and better final performance on both datasets. Meanwhile,
its gold-versus-top-incorrect margin rises rapidly early in training and then
fluctuates around a stable positive level. Accuracy and boundary margin show
similar dynamics, improving rapidly before stabilizing. This qualitative
alignment suggests that \NAME{} enhances finite-candidate prediction by
increasing candidate separation. Furthermore, the highest-scoring candidate agrees with the parsed
greedy prediction in at least $99.9\%$ of examples on each of the
eight test sets, supporting the empirical alignment between
margin-aware rewards and generated predictions
(see Appendix~\ref{sec:reward_decision_alignment}).

\begin{figure}[t]
    \centering
    \includegraphics[width=\columnwidth]{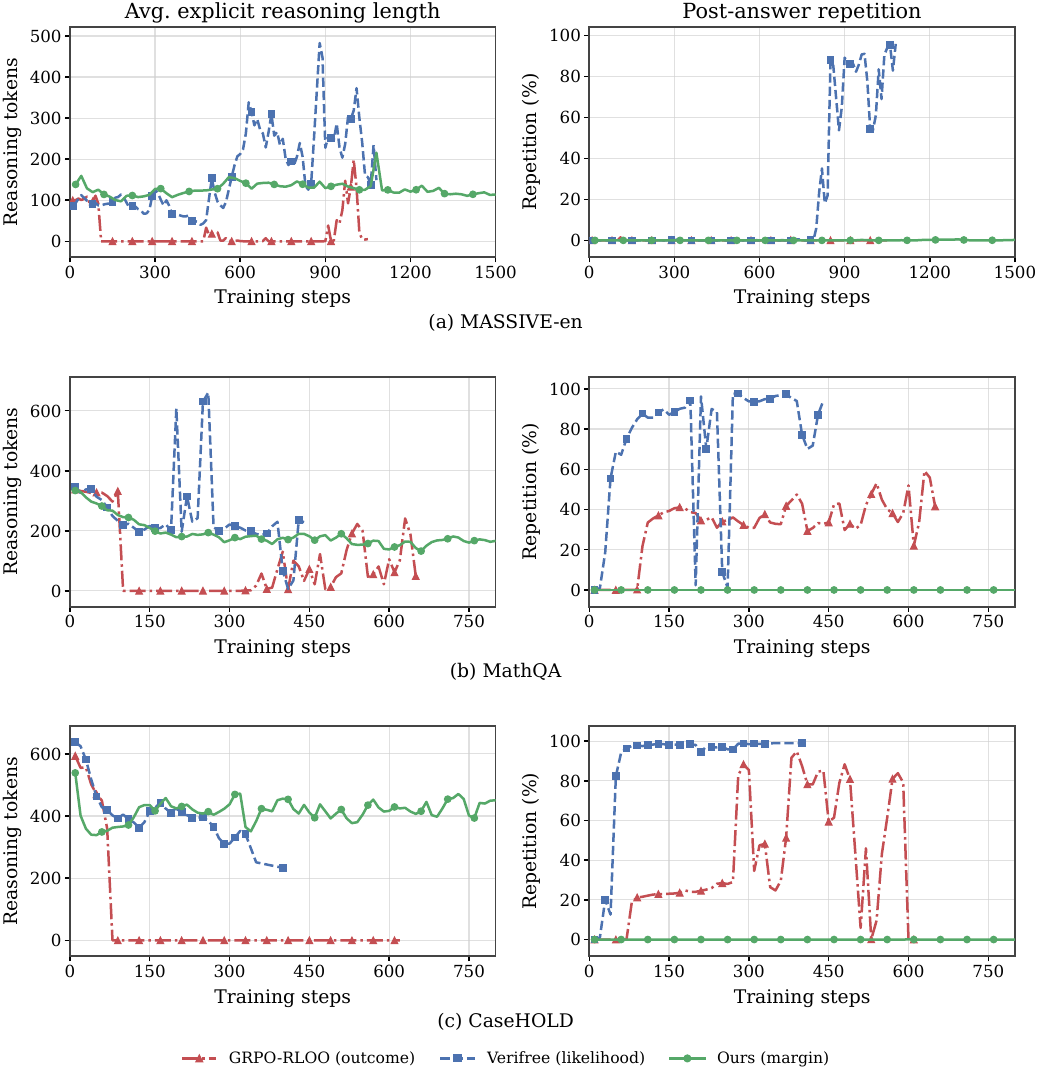}
    \caption{
    Reasoning stability analysis. The left panels report the number of tokens before the first
    answer marker, and the right panels report post-answer bigram repetition.
    }
    \label{fig:reasoning_stability}
\end{figure}
\paragraph{Reasoning Stability Analysis}
\label{sec:reasoning_stability}
To investigate whether reward design affects reasoning stability, we analyze generation behavior under different RLVR objectives by reasoning preservation and repetition percentage in reasoning paths. We evaluate reasoning preservation using the number of tokens before the first \texttt{Classification result:} marker and measure post-answer degeneration with bigram repetition rate \cite{holtzman2020curious}. As shown in Figure~\ref{fig:reasoning_stability}, binary rewards often shorten reasoning traces, while VeriFree produces longer but unstable generations with severe repetition. In contrast, \NAME{} maintains stable reasoning lengths and near-zero
post-answer repetition on the evaluated datasets, indicating more
stable generation behavior.

\paragraph{Analysis of Advantage Collapse.}
\label{sec:reward_informativeness}

\begin{figure}[!htbp]
    \centering
    \includegraphics[width=\columnwidth]{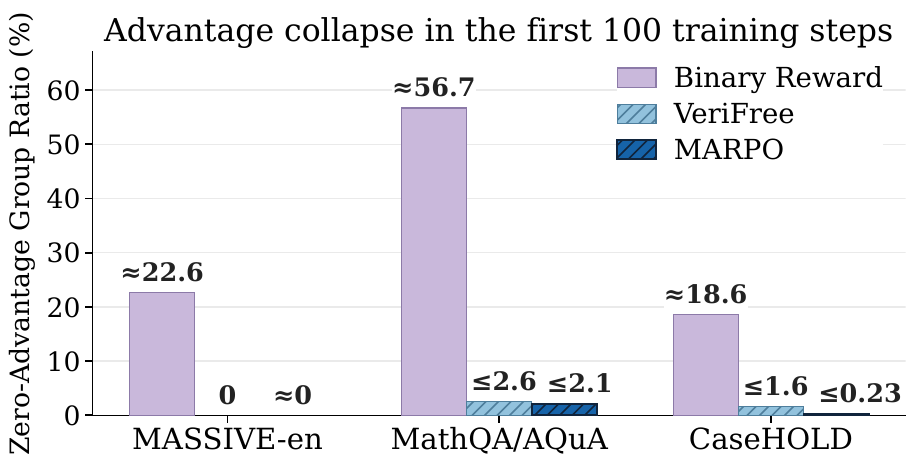}
    \caption{
    Zero-advantage group ratio during the first 100 training steps.
    Bars show the mean fraction of rollout groups whose group-relative
    advantages are exactly zero for all trajectories.
    }
    \label{fig:reward_zero_ratio}
\end{figure}

We measure the \textit{zero-advantage group ratio}, i.e., the fraction
of rollout groups in which all trajectories receive zero RLOO advantages.
This metric directly reflects collapse in group-relative optimization. As shown in Figure~\ref{fig:reward_zero_ratio}, binary rewards lead to
substantial advantage collapse, reaching about $22.6\%$ on MASSIVE-en,
$56.7\%$ on MathQA/AQuA, and $18.6\%$ on CaseHOLD in the first 100
training steps. In contrast, VeriFree reduces the ratio to $0\%$,
$\leq 2.6\%$, and $\leq 1.6\%$, while \NAME{} further reduces it to
approximately $0\%$, $\leq 2.1\%$, and $\leq 0.23\%$, respectively.
These results show that continuous candidate-based rewards largely
mitigate early-stage advantage collapse, and that the margin-aware
reward in \NAME{} preserves informative within-group variation more
effectively than binary rewards.
\paragraph{Computational Efficiency.}
On AQuA, the margin reward increases training time per step by
only $6.1\%$ over binary RLOO and $0.16\%$ over gold-only scoring.
Batched candidate scoring keeps the additional computational cost
modest. Detailed timing results are provided in
Appendix~\ref{sec:computational_efficiency}.

\section{Conclusion}
In this work, we identify the limitation of existing RLVR reward designs for classification tasks, where binary rewards lack discrimination and likelihood-based rewards fail to capture competition among candidate labels. To address this issue, we propose \NAME{} framework to explicitly model the relative advantage among labels through margin-based rewards and dynamically select samples near the candidate decision boundary for optimization. Extensive experiments demonstrate that \NAME{} consistently outperforms existing RLVR approaches across various classification benchmarks, highlighting the importance of decision-aligned reward design for reinforcement learning in classification tasks.

\bibliography{aaai2027}

\clearpage
\appendix

\section{Additional Details of Margin-Aware Curriculum Learning}
\label{sec:appendix_macl_details}

This appendix supplements the formulation of Margin-Aware Curriculum Learning
(MACL) in Section~\ref{sec:bfc}. Rather than repeating the definitions in
Equations~\ref{eq:bfc_statistics}--\ref{eq:bfc_weight}, we clarify their
statistical interpretation, parameter effects, and implementation semantics.
MACL operates only at the sample-selection level and does not introduce an
additional reward or modify the policy objective.

\paragraph{Interpretation of Rollout Statistics.}

In Equation~\ref{eq:bfc_statistics}, $n$ indexes a training example, $u$
indexes the curriculum round, $i$ indexes one of the $G$ rollouts, and
$r_{n,i}^{\mathrm{MA}}$ is the MA reward produced by rollout $i$ for example
$n$. The mean $\mu_n^{(u)}$ is therefore the sample's average signed
gold-versus-top-incorrect margin.

The sign of $\mu_n^{(u)}$ identifies the average side of the current decision
boundary. A positive value indicates that the gold label outranks its
strongest competitor on average, a negative value indicates the opposite,
and a value close to zero indicates weak candidate separation. MACL uses
$\lvert\mu_n^{(u)}\rvert$ because both weakly correct and weakly incorrect
examples may remain informative near the zero-margin boundary.

The standard deviation $\sigma_n^{(u)}$ measures disagreement among rollout
margins. A small value indicates that different reasoning trajectories induce
similar candidate separation, whereas a large value indicates that the
separation is sensitive to the sampled trajectory. Thus,
$\sigma_n^{(u)}$ is a dispersion measure: larger values correspond to lower
rollout consistency. It complements $\mu_n^{(u)}$ because a mean close to
zero may result either from consistently small margins or from positive and
negative margins canceling across rollouts.

\paragraph{Robust Round-Level Scaling.}

The quantities $a_{\mu}^{(u)}$ and $a_{\sigma}^{(u)}$ in
Equations~\ref{eq:bfc_proximity} and~\ref{eq:bfc_dispersion} are robust
round-level scales. Here, $\mathcal{S}_u$ denotes the set of examples with
available rollout statistics at round $u$, and $m$ is a dummy index over this
set. Importantly, these median statistics do not replace the sample-specific
values $\mu_n^{(u)}$ and $\sigma_n^{(u)}$. They normalize their scales so that
curriculum scores remain comparable as the reward distribution changes during
training. We use medians rather than means to reduce sensitivity to examples
with unusually large margins or rollout dispersion.

The boundary-proximity score $d_n^{(u)}$ defined in
Equation~\ref{eq:bfc_proximity} satisfies
\[
0<d_n^{(u)}\leq1.
\]
It reaches its maximum when $\mu_n^{(u)}=0$ and decreases as
$\lvert\mu_n^{(u)}\rvert$ increases. The parameter $\tau_{\mu}>0$ controls
the effective boundary bandwidth. A smaller $\tau_{\mu}$ concentrates the
curriculum more narrowly around the zero-margin boundary, while a larger
value retains more moderately separated examples. The constant
$\varepsilon>0$ prevents division by zero when the round-level median is
close to zero.

The bounded dispersion score $g_n^{(u)}$ in
Equation~\ref{eq:bfc_dispersion} satisfies
\[
0\leq g_n^{(u)}<1.
\]
It is zero when all rollout margins are identical and increases with
$\sigma_n^{(u)}$. The parameter $\tau_{\sigma}>0$ controls its saturation:
a smaller value makes the score more sensitive to moderate rollout
disagreement, while a larger value causes it to increase more slowly.
Bounding this term prevents extreme rollout variance from creating an
unbounded curriculum priority.

\paragraph{Multiplicative Curriculum Score.}

Equation~\ref{eq:bfc_weight} combines the two signals as
\[
w_n^{(u)}
=
d_n^{(u)}
\left(1+\lambda_{\sigma}g_n^{(u)}\right),
\]
where $\lambda_{\sigma}\geq0$ controls the auxiliary contribution of rollout
dispersion. Since $d_n^{(u)}\in(0,1]$ and $g_n^{(u)}\in[0,1)$, the resulting
score satisfies
\[
0<w_n^{(u)}\leq1+\lambda_{\sigma}.
\]

The multiplicative form preserves boundary proximity as the primary selection
criterion. The factor $d_n^{(u)}$ determines the overall priority, while
$1+\lambda_{\sigma}g_n^{(u)}$ provides only a bounded preference for examples
whose margins vary across reasoning trajectories. Consequently, an example
far from the boundary cannot receive a high priority solely because of large
rollout dispersion.

The score $w_n^{(u)}$ is used only for ranking examples. It is not a
probability, need not sum to one over the training set, and may exceed one
when $\lambda_{\sigma}>0$.

\begin{table}[t]
\centering
\footnotesize
\setlength{\tabcolsep}{4pt}
\renewcommand{\arraystretch}{1.08}
\begin{tabular}{@{}lp{0.68\columnwidth}@{}}
\toprule
\textbf{Symbol} & \textbf{Meaning} \\
\midrule
$n$ & Index of a training example \\
$u$ & Index of a curriculum round \\
$i$ & Rollout index within a group \\
$G$ & Number of rollouts generated per example \\
$\mathcal{S}_u$ & Examples with available statistics at round $u$ \\
$a_{\mu}^{(u)}$ & Median absolute mean margin at round $u$ \\
$a_{\sigma}^{(u)}$ & Median rollout dispersion at round $u$ \\
$\tau_{\mu}$ & Bandwidth of the boundary-proximity score \\
$\tau_{\sigma}$ & Saturation control of the dispersion score \\
$\lambda_{\sigma}$ & Maximum strength of the dispersion contribution \\
$\varepsilon$ & Numerical-stability constant \\
\bottomrule
\end{tabular}
\caption{Symbols and control parameters used by MACL.}
\label{tab:appendix_macl_symbols}
\end{table}

\paragraph{Class-Wise Selection and Score Refresh.}

As described in Section~\ref{sec:bfc}, eligible examples with
cached statistics are ranked by $w_n^{(u)}$ within each gold-label
class. Up to $K_c^{(u+1)}$ examples are selected from class $c$,
with unfilled quotas completed by random sampling from the same
class. This procedure prevents classes with systematically
different margin scales from dominating the selected subset.

Sampling priorities are refreshed every 100 training steps using
cached rollout statistics. Uniform sampling from the full training
set allows previously excluded examples to re-enter training.
Their statistics are updated upon revisiting using fresh rollouts;
otherwise, the cached statistics persist.

Finally, MACL modifies only example sampling. Its statistics
are not used to normalize, transform, or clip the training reward
or group-relative advantages.

\section{Experimental and Reproducibility Details}
\label{sec:appendix_reproducibility}

This appendix provides the dataset, prompt, implementation, and training
details required to reproduce our experiments.

\subsection{Datasets, Splits, and Preprocessing}
\label{sec:appendix_datasets}

Table~\ref{tab:appendix_dataset_statistics} summarizes the eight benchmarks.
We use the predefined splits for all datasets except THUCNews, which is
stratified into training, validation, and test sets with a $9{:}1{:}1$ ratio
and random seed $42$, after retaining at most $5{,}000$ documents per class.

\begin{table*}[t]
\centering
\scriptsize
\setlength{\tabcolsep}{3.2pt}
\renewcommand{\arraystretch}{1.08}
\resizebox{\textwidth}{!}{%
\begin{tabular}{@{}cccccccc@{}}
\toprule
\textbf{Dataset}
&
\textbf{Task}
&
\textbf{Lang.}
&
\boldmath$\boldsymbol{K}$
&
\textbf{Train}
&
\textbf{Valid}
&
\textbf{Test}
&
\textbf{Candidate Representation}
\\
\midrule
\textsc{MASSIVE-en}
& Intent classification
& EN & 18
& 11,514 & 2,033 & 2,974
& English label name
\\
\textsc{MASSIVE-ch}
& Intent classification
& ZH & 18
& 11,514 & 2,033 & 2,974
& Chinese label name
\\
THUCNews
& Topic classification
& ZH & 14
& 56,097 & 6,227 & 6,254
& Chinese label name
\\
ContractNLI
& Contract NLI
& EN & 3
& 7,191 & 1,037 & 2,091
& NLI label name
\\
AQuA
& Mathematical MCQA
& EN & 5
& 97,467 & 254 & 254
& Option letter
\\
MathQA
& Mathematical MCQA
& EN & 5
& 29,837 & 4,475 & 2,985
& Option letter
\\
CMExam
& Medical MCQA
& ZH & 5
& 51,326 & 6,403 & 6,405
& Option letter
\\
CaseHOLD
& Legal MCQA
& EN & 5
& 42,509 & 5,314 & 5,314
& Option letter
\\
\bottomrule
\end{tabular}}
\caption{
Dataset statistics before runtime length filtering. $K$ denotes the
candidate-space size. Classification tasks use label names as verbalizers,
whereas MCQA tasks use option letters.
}
\label{tab:appendix_dataset_statistics}
\end{table*}

Classification and NLI tasks use natural-language label names as candidate
verbalizers. MCQA prompts contain complete option texts but require an option
letter as the final answer. Candidate order is fixed and no candidate
permutation or label-noise injection is applied. Prompts longer than the
configured maximum length are filtered during loading. The default limit is
$1{,}024$ tokens, except for the MathQA curriculum run, which uses $4{,}096$
tokens.

\subsection{Prompt, Candidate Verbalizers, and Output Parsing}
\label{sec:appendix_prompt_and_parsing}

Each dataset instantiates the unified finite-candidate prompt shown in
Table~\ref{tab:appendix_prompt_template}. The task description, candidate set,
and answer marker are adapted to the language and task. The gold label is
stored separately and is not included in the prompt.

\begin{table}[t]
\centering
\small
\setlength{\fboxsep}{5pt}
\fbox{
\begin{minipage}{0.91\columnwidth}
\raggedright

\textbf{System:}

You are a \texttt{<task>} reasoning assistant.
Select the correct answer from the following candidates:

\texttt{<candidate\_1, \ldots, candidate\_K>}

After reasoning, output:

\texttt{Classification result: <candidate>}

The answer must belong to the candidate set.

\medskip
\textbf{User:}

\texttt{<input instance>}

First analyze the problem step by step, and then provide the final result.

\end{minipage}
}
\caption{
Unified English prompt template. Chinese tasks use the corresponding Chinese
instructions and the marker \ChineseAnswerMarker{}.
}
\label{tab:appendix_prompt_template}
\end{table}

English verbalizers are lowercased and tokenized with a leading space, whereas
Chinese verbalizers are used without one. For each rollout, the scoring
context retains the generated reasoning up to and including the final answer
marker, but removes the generated label and subsequent text. All candidates
are scored under this shared context using the rollout policy and mean
token-level log-probability. Candidate scoring is detached from policy
optimization.

The parser uses the final occurrence of
\texttt{Classification result:} or \ChineseAnswerMarker{}. It normalizes case,
whitespace, quotation marks, terminal punctuation, and angle brackets, and
accepts only labels belonging to the candidate set. Validation and test
accuracy are computed by exact match after normalization. In the audited
raw-margin implementation, valid outputs receive
$1.1r_{n,i}^{\mathrm{MA}}$, while missing, empty, or out-of-set outputs receive
a fixed reward of $-50$.

\subsection{Training Procedure}
\label{sec:training_procedure}

Algorithm~\ref{alg:marpo} summarizes the MARPO training procedure. For each
sampled response, we retain the reasoning prefix before the final answer label
and score all candidate verbalizers under the same context. The resulting MA
rewards are converted into leave-one-out advantages without
standard-deviation normalization. The optional MACL module changes only
example sampling and does not modify the reward or policy objective.

\begin{algorithm}[t]
\caption{MARPO Training}
\label{alg:marpo}
\begin{algorithmic}[1]

\REQUIRE Training set $\mathcal{D}$, candidate set $\mathcal{Y}$,
policy $\pi_{\theta}$, group size $G$
\ENSURE Updated policy parameters $\theta$

\STATE Initialize optional MACL statistics
$\mathcal{M}\gets\emptyset$

\FOR{each training iteration}
    \STATE Uniformly sample batch $\mathcal{B}$ from $\mathcal{D}$

    \IF{MACL is enabled}
        \STATE Inject margin-aware frontier examples into $\mathcal{B}$
    \ENDIF

    \STATE Set rollout policy
    $\pi_{\mathrm{old}}\gets\pi_{\theta}$

    \FOR{each $(x_n,y_n)\in\mathcal{B}$}
        \STATE Sample $G$ responses from
        $\pi_{\mathrm{old}}(\cdot\mid x_n)$

        \FOR{each rollout $i=1,\ldots,G$}
            \STATE Truncate the response before its final answer label
            to obtain reasoning prefix $z_{n,i}$

            \STATE Score every $c\in\mathcal{Y}$ using
            Equation~\ref{eq:candidate_score}

            \STATE Compute $r_{n,i}^{\mathrm{MA}}$ using
            Equation~\ref{eq:MAR_reward}

            \IF{output parsing and format validation succeed}
                \STATE Set $\tilde{r}_{n,i}\gets1.1r_{n,i}^{\mathrm{MA}}$
            \ELSE
                \STATE Set $\tilde{r}_{n,i}\gets-50$
            \ENDIF
        \ENDFOR

        \STATE Compute RLOO advantages from $\tilde{r}_{n,i}$
        using Equation~\ref{eq:MAR_advantage}

        \IF{MACL is enabled}
            \STATE Update cached statistics in $\mathcal{M}$
            for example $n$
        \ENDIF
    \ENDFOR

    \STATE Update $\theta$ with the clipped policy objective

    \IF{MACL is enabled and the 100-step refresh interval is reached}
        \STATE Refresh class-wise sampling priorities from
        cached statistics $\mathcal{M}$
    \ENDIF
\ENDFOR

\RETURN $\theta$

\end{algorithmic}
\end{algorithm}

\subsection{Hyperparameters and Evaluation}
\label{sec:appendix_hyperparameters}

The main training runs use a single node equipped with eight NVIDIA
A100 GPUs. We implement MARPO with \texttt{verl}, using an FSDP actor and
vLLM for rollout generation. The policy is fully fine-tuned with gradient
checkpointing. We use group size $G=8$, training batch size $32$, PPO
mini-batch size $32$, PPO micro-batch size $4$ per GPU, and AdamW with a
learning rate of $1\times10^{-6}$.

Training rollouts use temperature $1.0$, top-$p=1.0$, and top-$k=-1$.
Checkpoints are selected by validation accuracy, and the corresponding test accuracy is reported. RLOO advantages
are computed without standard-deviation normalization, advantage clipping, or
reward clipping. The KL-loss and entropy coefficients are $0.02$ and $0.01$,
respectively.

The main MARPO configuration uses mean token log-probability, the
maximum-scoring incorrect candidate, and the raw signed margin. MACL uses
$\tau_{\mu}=1.0$, $\lambda_{\sigma}=0.5$, an eligibility threshold of
$d_{\min}=0.1$, and refreshes sampling priorities every $100$ training steps.

\subsection{Comparison with Candidate-Normalized Rewards}
\label{sec:appendix_candidate_rewards}

To further investigate the effectiveness of the proposed MA reward,
we compare it with two alternative reward formulations that explicitly
consider competition among candidate labels. Specifically, we define
the candidate-normalized gold-label score and its logarithm as:
\begin{equation}
\begin{aligned}
q_y &=
\frac{\exp(s_y)}
{\sum_{c\in\mathcal{Y}}\exp(s_c)},\\
\log q_y &=
s_y-\log\sum_{c\in\mathcal{Y}}\exp(s_c),
\end{aligned}
\end{equation}
where $s_c$ denotes the length-normalized label score defined in
Equation~\ref{eq:candidate_score}. For multi-token verbalizers,
$q_y$ represents a distribution induced by the length-normalized
scores rather than normalized full-sequence probabilities.

All three reward formulations are evaluated using RLOO without
standard-deviation normalization and with MACL disabled.
As shown in Table~\ref{tab:candidate_reward_controls}, the proposed
MA reward outperforms both candidate-normalized alternatives across
all three evaluated datasets. These results further support the
effectiveness of explicitly modeling the relative advantage of
the gold label over its strongest incorrect competitor.

\begin{table}[t]
\centering
\small
\setlength{\tabcolsep}{5pt}
\renewcommand{\arraystretch}{1.12}
\resizebox{\columnwidth}{!}{%
\begin{tabular}{lccc}
\toprule
\textbf{Reward Design} &
\shortstack{\textbf{MASSIVE}\\\textbf{-en}} &
\textbf{MathQA} &
\textbf{CMExam} \\
\midrule
Candidate Softmax ($q_y$)
& 87.00 & 80.30 & 74.40 \\
Log Candidate Softmax ($\log q_y$)
& 88.00 & 88.10 & 76.30 \\
\textbf{MA Reward}
& \textbf{91.50} & \textbf{89.70} & \textbf{78.56} \\
\bottomrule
\end{tabular}}
\caption{Comparison with candidate-normalized reward formulations
on Qwen3-4B-Instruct using RLOO without standard-deviation
normalization and with MACL disabled. All values are test accuracy (\%).}
\label{tab:candidate_reward_controls}
\end{table}

\subsection{Impact of Label Verbalization}
\label{sec:label_verbalization}

All MCQA answer verbalizers are single tokens under the Qwen3
tokenizer, whereas $86.8\%$ (46 out of 53) of the text-classification
verbalizers are single tokens. To investigate the impact of label
verbalization, we retrain \NAME{} without MACL on two text classification
datasets by mapping the original class labels to letters.
The mapping is either fixed across examples or randomly assigned
for each example and specified in the prompt.

\begin{table}[t]
\centering
\small
\setlength{\tabcolsep}{5pt}
\renewcommand{\arraystretch}{1.12}
\resizebox{\columnwidth}{!}{%
\begin{tabular}{@{}lcc@{}}
\toprule
\textbf{Label Mapping} &
\textbf{MASSIVE-en} &
\textbf{ContractNLI} \\
\midrule
Original labels & 91.50 & 85.10 \\
Fixed letter mapping & \textbf{91.56} & 84.86 \\
Random letter mapping & 91.53 & \textbf{86.84} \\
\bottomrule
\end{tabular}}
\caption{Impact of label verbalization on \NAME{} without MACL.
All values are test accuracy (\%).}
\label{tab:label_mapping}
\end{table}

As shown in Table~\ref{tab:label_mapping}, replacing the original
class labels with letters does not systematically reduce classification
accuracy, suggesting that label length alone is insufficient to explain
the performance differences across task types. Since this comparison
also changes the verbalizers and prompts without retraining the
binary-reward baseline, it does not isolate the effect of label length
on relative performance gains.

\subsection{Reward--Decision Alignment Analysis}
\label{sec:reward_decision_alignment}

\paragraph{Decision Agreement.}
While the MA reward is computed from candidate scores conditioned
on reasoning prefixes, classification accuracy is evaluated using
parsed answers from greedy-generated responses. To examine their
empirical consistency, we recompute candidate scores under the
generated reasoning prefixes and compare the highest-scoring candidate
with the parsed prediction.

Across the eight test sets, the agreement rate is at least $99.9\%$
on each dataset. These results indicate strong empirical consistency
between candidate-based decisions and generated predictions.
However, since both decisions share the same answer position and
reasoning context, their agreement does not establish formal
equivalence between the two decision rules.

\paragraph{Reward Ranking Ability.}
We further investigate whether the MA reward effectively distinguishes
correct reasoning trajectories from incorrect ones. For each prompt,
we sample five responses at temperature $1.0$ and compute within-prompt
reward-ranking AUC over groups containing both correct and incorrect
responses.

\begin{table}[t]
\centering
\small
\setlength{\tabcolsep}{8pt}
\renewcommand{\arraystretch}{1.12}
\begin{tabular}{@{}lcc@{}}
\toprule
\textbf{Dataset} &
\textbf{Gold-only} &
\textbf{MA Reward} \\
\midrule
CMExam & 0.8711 & \textbf{0.9966} \\
THUCNews & 0.9497 & \textbf{0.9665} \\
AQuA & \textbf{0.9848} & 0.9773 \\
CaseHOLD & \textbf{0.9787} & 0.9713 \\
\bottomrule
\end{tabular}
\caption{Within-prompt macro-AUC of gold-only likelihood and
margin-aware rewards on four datasets with available numerical
comparisons. Higher values indicate better reward ranking.}
\label{tab:reward_auc}
\end{table}

As shown in Table~\ref{tab:reward_auc}, the MA reward achieves
higher AUC on CMExam and THUCNews, while gold-only likelihood
performs slightly better on AQuA and CaseHOLD. These results suggest
that the benefit of margin-aware reward ranking is task dependent.

\subsection{Computational Efficiency}
\label{sec:computational_efficiency}

We profile three reward designs on AQuA using Qwen3-4B-Instruct
with five candidates, a batch size of 32, and eight rollouts per
prompt. All runs use the same hardware and training configuration,
with validation and checkpointing disabled. We report average
timings over steps 3--12 of the 12-step runs.

\begin{table}[t]
\centering
\small
\setlength{\tabcolsep}{4pt}
\renewcommand{\arraystretch}{1.12}
\resizebox{\columnwidth}{!}{%
\begin{tabular}{@{}lccc@{}}
\toprule
\textbf{Stage (s/step)} &
\textbf{RLOO} &
\textbf{Gold-only} &
\textbf{Margin} \\
\midrule
Rollout generation  & 28.98 & 28.68 & 28.97 \\
Reward computation  & 0.08  & 4.16  & 4.13  \\
Old log-probability & 4.44  & 4.03  & 4.13  \\
Reference (KL)      & 3.88  & 3.76  & 3.73  \\
Actor update        & 16.74 & 16.69 & 16.46 \\
\midrule
\textbf{Total step time}
& \textbf{54.16} & \textbf{57.38} & \textbf{57.47} \\
\bottomrule
\end{tabular}}
\caption{Training time per step on AQuA. Gold-only denotes
the VeriFree-style likelihood reward rather than its full
training objective. Total times are directly recorded by
the profiler.}
\label{tab:training_cost}
\end{table}

As shown in Table~\ref{tab:training_cost}, the margin reward
introduces only $6.1\%$ additional per-step cost over binary RLOO
and $0.16\%$ over gold-only scoring. Candidate scores are computed
through batched, detached policy forward passes without a
separate reward model. This comparison measures reward-scoring
overhead rather than the additional cost of MACL.

\section{Case Study and Limitations}
\label{sec:appendix_cases}

\subsection{Case Study}
\label{sec:appendix_case_study}

To complement the reasoning-stability analysis in
Section~\ref{sec:reasoning_stability}, we compare representative generations
from GRPO-RLOO, VeriFree, and \NAME{} on the same MathQA example. The outputs
are collected from checkpoints at similar training stages.

Table~\ref{tab:appendix_case_study} presents the complete input prompt and
the corresponding generations. The gold answer is option \texttt{a}.

\begin{table}[!htbp]
\centering
\small
\setlength{\tabcolsep}{4pt}
\renewcommand{\arraystretch}{1.08}
\begin{tabular}{@{}lccc@{}}
\toprule
\textbf{Dataset}
&
\textbf{GRPO}
&
\boldmath$\boldsymbol{\NAME{}}$
&
\boldmath$\boldsymbol{\Delta}$
\\
\midrule

\multicolumn{4}{@{}l}{\textit{Semantically overlapping labels}} \\
EMOTION
& 89.50
& 88.60
& $-0.90$
\\
SST-5
& 56.65
& 52.65
& $-4.00$
\\

\midrule

\multicolumn{4}{@{}l}{\textit{Large candidate space}} \\
iFlytek
& 59.80
& 52.00
& $-7.80$
\\

\midrule

\multicolumn{4}{@{}l}{\textit{Limited accuracy headroom}} \\
ARC-Challenge
& 94.25
& 94.25
& $0.00$
\\
SecBench
& 94.14
& 93.65
& $-0.49$
\\

\bottomrule
\end{tabular}
\caption{
Representative boundary conditions of \NAME{}. The improvement
$\Delta$ is measured in percentage points relative to GRPO.
}
\label{tab:appendix_failure_cases}
\end{table}

\begin{table*}[!t]
\centering
\setlength{\fboxsep}{6pt}
\fbox{
\begin{minipage}{0.96\textwidth}

\small
\raggedright

\textbf{Input Prompt}

\medskip
\textbf{System:}

You are a math reasoning assistant. Given a word problem and five candidate
answer options, your task is to determine which option is correct.

Candidate options: \texttt{a, b, c, d, e}

After thinking, output your answer in the following format:

\texttt{Classification result: <option letter>}

\medskip
\textit{Note: You must choose from the given candidate options; do not invent
new answers or option letters.}

\medskip
\textbf{User:}

Please solve the following word problem and select the correct option from the
five candidates.

\medskip
\textbf{Problem:}

A shopkeeper sold an article after offering a discount of $5\%$ and earned a
profit of $31.1\%$. What would have been the percentage profit if no discount
had been offered?

\medskip
\textbf{Options:}

\texttt{a) 38}

\texttt{b) 27.675}

\texttt{c) 30}

\texttt{d) data inadequate}

\texttt{e) none of these}

\medskip
First reason step by step about the problem, and then give the classification
result as the option letter.

\medskip
\hrule
\medskip

\footnotesize
\centering
\setlength{\tabcolsep}{4pt}
\renewcommand{\arraystretch}{1.15}

\begin{tabular}{
@{}
p{0.15\linewidth}
p{0.49\linewidth}
p{0.07\linewidth}
p{0.20\linewidth}
@{}
}
\toprule
\textbf{Method}
&
\textbf{Generated Reasoning}
&
\textbf{Answer}
&
\textbf{Observation}
\\
\midrule

GRPO-RLOO

&
No explicit reasoning is generated. The model directly outputs
\texttt{Classification result: b}.
&
\texttt{b}
&
Incorrect. The requested chain of thought collapses into an answer-only
response.
\\

\midrule

VeriFree

&
The model incorrectly computes
$100\times1.311\times0.95=124.545$ and derives a profit of $24.545\%$.
It then chooses the closest option, \texttt{b}. After reaching this answer,
the generation repeatedly confirms that \texttt{b} is a valid candidate and
reproduces \texttt{Classification result: b} many times.
&
\texttt{b}
&
Incorrect. The solution applies the discount in the wrong direction and
subsequently degenerates into repetitive self-confirmation.
\\

\midrule

\NAME{}

&
Let the cost price be $100$. A profit of $31.1\%$ after discount gives a
discounted selling price of $131.1$. Since this equals $95\%$ of the marked
price, the marked price is
$131.1/0.95=138$. Without the discount, the profit is therefore
$138-100=38\%$.
&
\texttt{a}
&
Correct. The reasoning is complete, concise, and consistent with the final
answer.
\\

\bottomrule
\end{tabular}

\end{minipage}
}
\caption{
MathQA input and representative generations from three reward designs. The
gold answer is option \texttt{a}. GRPO-RLOO produces an answer-only response,
while VeriFree generates an incorrect and highly repetitive trajectory.
\NAME{} preserves a coherent reasoning chain and predicts the correct option.
}
\label{tab:appendix_case_input}
\label{tab:appendix_case_study}
\end{table*}

In this example, the outcome-based reward fails to preserve the requested
reasoning process and yields an answer-only response. The likelihood-based
reward retains an explicit chain of thought, but an early calculation error
develops into repeated self-confirmation. In contrast, \NAME{} produces a
concise derivation whose intermediate calculations directly support the
correct answer. This behavior is consistent with the aggregate analysis in
Section~\ref{sec:reasoning_stability}: \NAME{} better preserves explicit
reasoning than GRPO-RLOO while avoiding the repetitive degeneration observed
with VeriFree.

\subsection{Limitations}
\label{sec:appendix_limitations}

Table~\ref{tab:appendix_failure_cases} summarizes representative settings in
which \NAME{} provides limited gains or underperforms the outcome-based
baseline.

First, semantically overlapping or ordinal labels, such as those in EMOTION
and SST-5, may not form clear decision boundaries, causing the strongest
negative to overemphasize small differences between neighboring labels.
Second, in large candidate spaces such as iFlytek, several incorrect
candidates may receive similar scores, making the strongest competitor
unstable and increasing scoring cost. Third, MACL offers limited benefit when
the baseline is already near saturation, as on ARC-Challenge and SecBench.

More broadly, \NAME{} requires an explicitly enumerable candidate space, and
its cost grows with the number and length of candidate verbalizers. It is
therefore less suitable for open-ended generation or very large label spaces.
Future work may explore more robust negative aggregation and scalable
candidate selection.

\end{document}